%% file: main.tex
\PassOptionsToPackage{hyphens}{url}
\documentclass[journal]{IEEEtran}

\usepackage{algorithm}
\usepackage{algpseudocode}
\usepackage{amsmath, amssymb} 
\usepackage{bm} 
\usepackage{booktabs} 
\usepackage{siunitx} 
\usepackage{multirow}
\usepackage[nonumberlist,acronym,toc,section=paragraph]{glossaries}
\usepackage{graphicx}
\usepackage[official]{eurosym}
\usepackage{csquotes}
\usepackage{color}
\usepackage{cite}
\usepackage{url}
\usepackage{dsfont}
\usepackage{subfig}
\usepackage{subcaption}
\usepackage[hidelinks]{hyperref}
\usepackage{zref-clever}
\zcsetup{cap,comp=true}
\zcRefTypeSetup{equation}{
  Name-sg-ab =, name-sg-ab =,
  Name-pl-ab =, name-pl-ab =,
  abbrev, 
}
\zcRefTypeSetup{figure}{
  name-sg-ab = fig.,   
  Name-sg-ab = Fig.,   
  name-pl-ab = figs,  
  Name-pl-ab = Figs,  
  abbrev = true       
}
\newcommand{\cref}[1]{\zcref{#1}}
\newcommand{\Cref}[1]{\zcref[capfirst]{#1}}

\usepackage{xcolor}

\newcommand{\pu}{\,\mathrm{pu}}

\begin{document}
\title{Fast, Data-driven Congestion Management using Phase-shifting Transformers}

\author{
        Christoffel Doorman$^{*}$, 
        Luis Piloto$^{*}$, 
        Kyri Baker$^{*}$, 
        Eric Perim, 
        Sofia Liguori, 
        Miha Zgubi\v{c}, 
        Steven Bohez, 
        Azzeddine Chenine, 
        Michael Klamkin,
        Yuan Chen,
        Sophie Elster, 
        Sims Witherspoon, 
        Stijn Depla,\\
        Andreas Fidjeland, 
        Anna Koivuniemi, 
        Peter Battaglia, and 
        Marc Peter Deisenroth%
\thanks{$^{*}$Equal contributions.}%
\thanks{All authors are with Google DeepMind.}}

\include{acronyms}

\maketitle

\begin{abstract}
\input{sections/00_abstract}
\end{abstract}


\glsresetall

\section{Introduction}
\input{sections/01_introduction}

\section{Optimization Formulation}
\input{sections/02_optimization_formulation}

\section{GNN Model}
\input{sections/03_gnn_model}

\section{Dataset Generation}\label{sec:dataset}
\input{sections/04_dataset_generation}

\begin{figure*}[t!]
    \centering
    \includegraphics[width=0.98\linewidth]{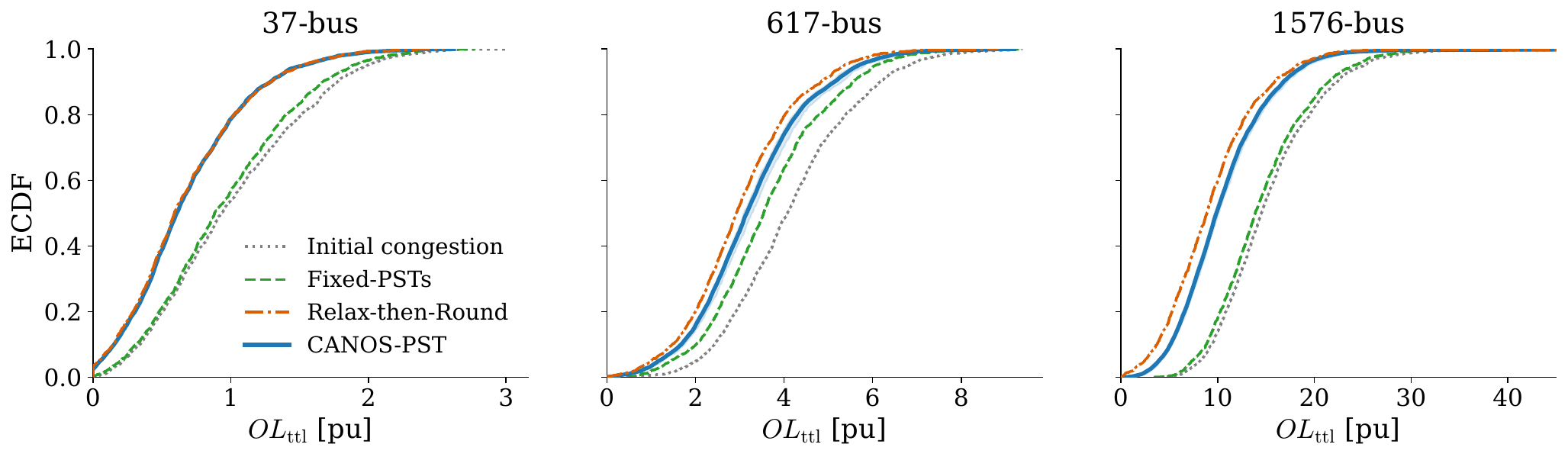}
    \caption{Empirical cumulative distribution functions (ECDFs) of total overload $OL_{\mathrm{ttl}}$ across evaluation scenarios for the three test networks. For all grids, CANOS-PST shifts the full overload distribution leftwards (lowering congestion) and closely tracks Relax-then-Round. The large gap to Fixed-PSTs confirms that active \gls{pst} control drives congestion relief. For CANOS-PST, curves and shaded bands show the mean and min--max envelope across 10 seeds. For the 1576-bus grid, the x-axis is truncated at $45\pu$, omitting rare tail outliers.}
    \label{fig:overall_results}
\end{figure*}

\section{Baselines}\label{sec:baselines}
\input{sections/05_baselines}

\section{Evaluation Metrics}\label{sec:eval_metrics}
\input{sections/06_evaluation_metrics}

\section{Results}
\input{sections/07_results}

\section{Conclusion}
\input{sections/08_conclusion}

\section{Acknowledgments}
\input{sections/11_acknowledgement}

\bibliographystyle{IEEEtran}
\bibliography{main}

\appendix

\subsection{GNN Model and Training Details}
\input{sections/A_training_details}\label{app:training_details}

\subsection{Baseline Convergence}\label{app:baseline_convergence}
\input{sections/B_baseline_convergence}

\subsection{Dataset Generation Details}\label{app:dataset}
\input{sections/C_dataset_details}

\end{document}

%% file: acronyms.tex
\newacronym{pst}{PST}{Phase-Shifting Transformer}
\newacronym{minlp}{MINLP}{Mixed-Integer Nonlinear Program}
\newacronym{facts}{FACTS}{Flexible AC Transmission Systems}
\newacronym{ml}{ML}{Machine Learning}
\newacronym{gnn}{GNN}{Graph Neural Network}
\newacronym{opf}{OPF}{Optimal Power Flow}
\newacronym{canos}{CANOS}{Constraint-Augmented Neural OPF Solver}
\newacronym{goc3}{GOC3}{Grid Optimization Competition Challenge~3}
\newacronym{ecdf}{ECDF}{empirical cumulative distribution function}

%% file: sections/00_abstract.tex
%
Congestion is a growing challenge in modern transmission power grids. Phase-shifting transformers (PSTs) offer a cost-effective means to redirect power flows and mitigate overloads, but determining their optimal, discrete settings requires solving a mixed-integer nonlinear program. Most existing approaches rely on either linearized approximations for time-sensitive operations or more accurate but slower metaheuristic methods for longer-term planning. In this paper, we propose CANOS-PST, a graph neural network for fast, AC-accurate congestion management via PST tap optimization. The model incorporates a differentiable power flow solver that enforces AC power balance by construction. On realistic synthetic grids, we demonstrate that CANOS-PST produces near-optimal solutions in milliseconds on a range of different grid sizes and operating scenarios. This makes our model well-suited for both time-sensitive operational decisions and large-scale planning studies requiring evaluation of many scenarios.

%% file: sections/01_introduction.tex
\begin{figure*}[t!]
    \centering
    \includegraphics[width=1\textwidth]{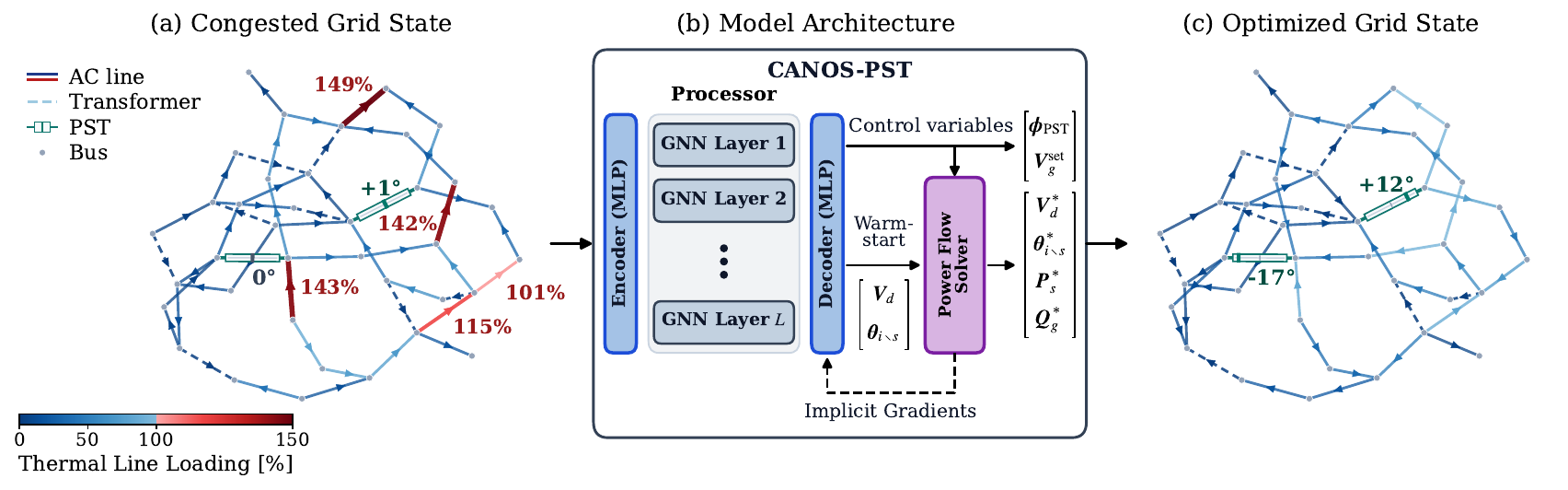}
    \caption{CANOS-PST congestion management on an example 37-bus network. Branch colors and widths indicate thermal loading, arrows show active power flow direction (parallel lines have been merged into single lines for clarity of exposition), and PST slider bars indicate phase-shift tap angles. (a) Severely congested initial grid state: overloaded lines are spread across the network and not always adjacent to PST branches. (b) CANOS-PST model architecture: an encode-process-decode GNN maps grid features through $L$ message passing layers to predict control variables $(\bm{\phi}_{\mathrm{PST}}, \bm{V}_g^{\mathrm{set}})$ and warm-start voltage estimates $(\bm{V}_d, \bm{\theta}_{i \setminus s})$. A differentiable power flow layer resolves physical AC feasibility, outputting the converged grid states $(\bm{V}_d^*, \bm{\theta}_{i \setminus s}^*, \bm{P}_s^*, \bm{Q}_g^*)$ and enabling end-to-end training via implicit gradients. (c) Optimized grid state: by coordinating PST tap angles (adjusting to $-17^\circ$ and $+12^\circ$), power is rerouted away from congested corridors, reducing line overloads across the network (note the reversed flow directions on several branches).}
    \label{fig:37_scenario_and_model}
\end{figure*}

Power grids are one of the largest and most complex human-made systems in existence. Controlling the flow and delivery of electricity across large interconnected networks is fundamentally challenging, and current shifts across demand, supply, and transmission are compounding the problem. First, demand is surging due to widespread electrification and urbanization. Second, the rapid shift toward intermittent renewable sources like wind and solar makes power supply increasingly volatile. Finally, existing grid infrastructure was not designed for this transition, in which renewable energy is often generated far from the loads it must serve.

Heavily influenced by these factors, alongside aging infrastructure and more frequent extreme weather events~\cite{GridStrat2023,miso2025probabilistic}, grid congestion has become increasingly prominent~
\cite{iea25}. Congestion occurs when power flow through network assets (like lines and transformers) reaches the limits required for safe grid operation. To relieve congestion, grid operators often rely on costly out-of-merit order dispatch~\cite{modogermany}. This can result in curtailment of renewable energy sources~\cite{7980865}, making it challenging for many jurisdictions to reach clean energy goals~\cite{iea25}, while also reducing operational margins and inflating electricity prices~\cite{congestioncomparison15}. In 2022, U.S. grid operators had an estimated \$20.8 billion in congestion costs~\cite{GridStrat2023}, while in Europe congestion management costs were estimated at \euro8.9 billion~\cite{Aurora25} in 2024. Additionally, European redispatch volumes and costs are expected to rise dramatically to around 800~TWh and \euro100 billion per year~\cite{jrc2024redispatch}. European markets are especially challenging: market clearing (determining which generators supply power and in what volumes) is largely decoupled from the physical operation of the grid, typically using a simplified, flow-based approach. A longer-term solution is to expand transmission capacity, but installing new lines can cost millions of dollars per mile~\cite{DeSantis2021} and often takes over a decade~\cite{CPAO23}.

Instead of resorting to modifying market clearing decisions or waiting years for costly grid expansion, grid operators and regulators are increasingly turning to lower-cost and more sustainable operational measures, including topology control, the use of power flow control devices, transformer tap changes, and dynamic adjustments of thermal line ratings. In 2026, for instance, the U.S. Federal Energy Regulatory Commission approved Southwest Power Pool's tariff revision allowing the use of topology reconfigurations to reduce congestion and lower costs~\cite{ferc_spp_topology_2026}.

In this work, we consider \glspl{pst}, which can help redistribute power flows across the network~\cite{Verboomen}. Unlike conventional transformers, which regulate voltage magnitude, \glspl{pst} inject a quadrature voltage component to shift the phase angle across the branch. Because transmission lines are predominantly inductive, active power transfer is governed primarily by branch phase angle differences rather than voltage magnitudes. Optimizing the joint tap positions of all \glspl{pst} to reroute power from congested corridors to lines with remaining headroom, while enforcing AC power flow constraints, is a challenging combinatorial problem. We focus on scenarios where congestion arises after market clearing, where active power generation setpoints are already fixed and operators must rely on transmission-side controls. The effectiveness of \glspl{pst} strongly depends on their location, and the optimization of \gls{pst} placement is a related, open planning problem~\cite{santos23}.

\subsection{Current Practice}
Some grid operators operate \glspl{pst} in automatic power flow control mode, where \gls{pst} tap changes happen when flows on specific lines reach predefined limits. This automated control is not necessarily optimal: while it may relieve a flow violation locally, it can shift congestion elsewhere. Furthermore, automated control can trigger excessive tap changes~\cite{Velco24}, causing mechanical wear-and-tear and reducing \gls{pst} lifespan. Operators also rely on manual or rule-based adjustments based on power flow or contingency analysis~\cite{Cook18}.

Beyond heuristics, existing optimization-based approaches to discrete \gls{pst} tap selection face a fundamental trade-off between physical accuracy and computational efficiency. \gls{minlp} formulations capture full AC physics and discrete tap positions, but are computationally expensive \cite{POURAKBARIKASMAEI2018240}. This limits their applicability in operations and in longer-term planning studies, where a large number of operational scenarios must be evaluated. Conversely, faster linearized approximations sacrifice physical accuracy, yielding solutions that may violate AC power flow constraints~\cite{BakerFeasible}.

Following market clearing, operators seek \gls{pst} tap settings that mitigate line overloads across both contingencies and a wide range of uncertain operating conditions, including varying load and renewable generation forecasts. Evaluating these scenarios requires solving many large-scale \glspl{minlp} within short operational timescales, which is impractical with conventional solvers.

\subsection{Related Work}
Previous \gls{pst} optimization frameworks address these tractability challenges either by only optimizing \glspl{pst} over small networks~\cite{Acha00, santos23}, using rule-based control~\cite{Momoh98}, relying on approximations of the AC power flow equations~\cite{10504593, BAGHERI2024110400, KAUSHAL2022108580}, or by including the full AC power flow equations but resorting to metaheuristic optimization techniques~\cite{KORAB2021107243, fenrg2022}.

\Gls{ml} models for purely continuous problems in power systems have been applied to standard AC \gls{opf} with great success in the past~\cite{ fioretto2020lagrangiandualityconstraineddeep, zamzam20,piloto2024canosfastscalableneural}. Congestion management problems have previously been addressed with \glspl{gnn} by using busbar splitting, but with linearized power flow equations~\cite{rajaei2026transferablegraphlearningtransmission}. Deep-learning-based MINLP solvers have shown great promise in solving some MINLP problems on fast timescales~\cite{tang2025learningoptimizemixedintegernonlinear}, but learning discrete transmission control settings under full AC power flow constraints remains an open challenge.


In this work, we propose CANOS-PST for congestion management via \gls{pst} optimization (\cref{fig:37_scenario_and_model}). Building upon \gls{canos}, a \gls{gnn} for solving AC OPF~\cite{piloto2024canosfastscalableneural}, we train a \gls{gnn} to solve a mixed-integer congestion management problem, learning to optimize discrete \gls{pst} settings with millisecond solve times while accounting for a full AC power flow model of the system. Our main contributions are:
\begin{enumerate}
    \item We develop a fast neural network model for AC power-flow-constrained congestion management that optimizes discrete \gls{pst} tap settings under fixed, post-market generator dispatch.
    \item Our model achieves millisecond solve times and scales significantly better than conventional \gls{minlp} optimizers, while closely matching their congestion relief. This speed supports grid operators in real-time operational settings and enables planners to evaluate thousands of scenarios in minutes.
    \item During training, AC power flow relationships are enforced by combining a \gls{gnn} with a differentiable power flow solver.
\end{enumerate}

%% file: sections/02_optimization_formulation.tex
Following market clearing, grid operators must address any resulting transmission congestion without modifying the bulk of the scheduled dispatch. To model this setting, we formulate a congestion management problem that minimizes thermal overloads by optimizing the discrete tap settings of \glspl{pst} subject to AC power flow physics and system operating limits.

\subsection{Objective Function}
The objective of the congestion management problem is to minimize the total line overloads across the network:
\begin{equation} \label{eq:objective}
    \min_{\alpha \ge 0} \sum_{(i,j) \in \mathcal{L}} \alpha_{ij},
\end{equation}
where $\alpha_{ij} \ge 0$ is a slack variable quantifying the thermal overload on the line connecting buses $i$ and $j$. Specifically, $\alpha_{ij}$ captures $\max\left(0, \sqrt{P_{ij}^2 + Q_{ij}^2} - S_{ij}^{\max}\right)$, with $P_{ij}$, $Q_{ij}$, and $S_{ij}^{\max}$ denoting active power flow, reactive power flow, and the line's thermal rating.

\subsection{Constraints}
The constraint set of the problem introduces non-convexities that make the optimization problem significantly harder to solve. The active and reactive power flows can be written as 
\begin{align}
    & P_{ij} = t^2_{ij} V_i^2 \left(g_{ij} + g_{sh,i}\right) - t_{ij} V_i V_j \left(g_{ij} \cos\left(\theta_i - \theta_j - \phi_{ij}\right)\right. \nonumber \\
    & \left.\qquad + b_{ij} \sin\left(\theta_i - \theta_j - \phi_{ij}\right)\right), \quad \forall \left(i,j\right) \in \mathcal{L}, \label{eq:p_flow_p} \\
    & Q_{ij} = -t^2_{ij} V_i^2 (b_{ij} + b_{sh,i}) - t_{ij} V_i V_j \left(g_{ij} \sin\left(\theta_i - \theta_j - \phi_{ij}\right)\right. \nonumber \\
    & \left.\qquad - b_{ij} \cos\left(\theta_i - \theta_j - \phi_{ij}\right)\right), \quad \forall \left(i,j\right) \in \mathcal{L}, \label{eq:q_flow_p}
\end{align}
where $V_{i}$ is the voltage magnitude at bus $i$, $\theta_i$ is the voltage angle at bus $i$, $\phi_{ij}$ is the voltage phase shift introduced by a \gls{pst} between buses $i$ and $j$, and $t_{ij}$ is a transformer tap ratio modifying voltage magnitude. We set $\phi_{ij}=0$ and $t_{ij}=1$ if no transformer exists between buses $i$ and $j$. Parameters $g_{ij}$ and $b_{ij}$ are the series conductance and susceptance of the line connecting buses $i$ and $j$, and $g_{sh,i}$ and $b_{sh,i}$ are the shunt conductance and susceptance at bus $i$, respectively. 

The AC power balance equations are thus
\begin{align}
    & \sum_{g \in \mathcal{G}_i} P_g - \sum_{d \in \mathcal{D}_i} P_{d} = \sum_{j \in \Omega_i} P_{ij}, \quad \forall i \in \mathcal{N}, \label{eq:pf_p} \\
    & \sum_{g \in \mathcal{G}_i} Q_{g} - \sum_{d \in \mathcal{D}_i} Q_{d} = \sum_{j \in \Omega_i} Q_{ij}, \quad \forall i \in \mathcal{N} ,\label{eq:pf_q}
\end{align}
where $\Omega_i$ is the set of all buses connected to bus $i$, $\mathcal{G}_i$ is the set of all generators connected to bus $i$, $\mathcal{D}_{i}$ is the set of all loads connected to bus $i$, $P_g$ ($Q_g$) denotes active (reactive) generation, $P_d$ ($Q_d$) denotes active (reactive) demand (which here is non-controllable), and $\mathcal{N}$ is the set of all buses. The remaining constraints are given as
\begin{align}
    & P_{g}^{\min} \le P_{g} \le P_{g}^{\max}, && \forall g \in \mathcal{G}_s, \quad \label{eq:p_slack_lim} \\
    &P_g = P_g^{\mathrm{set}}, && \forall g \in \mathcal{G} \setminus \mathcal{G}_s, \quad\\
    & Q_{g}^{\min} \le Q_{g} \le Q_{g}^{\max}, && \forall g \in \mathcal{G}, \quad \label{eq:q_gen_lim} \\
    & V_i^{\min} \le V_i \le V_i^{\max}, && \forall i \in \mathcal{N}, \quad \label{eq:v_lim} \\
    & V_g^{\min} \leq V_g^{\mathrm{set}} \leq V_g^{\max}, && \forall g \in \mathcal{G}, \quad\label{eq:v_setpoint}\\
    & \theta_s = 0^\circ, && \forall s \in \mathcal{G}_s, \quad \label{eq:slack_angle}
\end{align}
where $\mathcal{G}_s$ is the set of slack generators, which have flexible power output but fixed reference voltage angle, and $\mathcal{G} \setminus \mathcal{G}_s$ represents the set of non-slack generators whose active power output is fixed to its market-cleared setpoint $P_g^{\mathrm{set}}$. All generators have flexible reactive power output bounded by~\cref{eq:q_gen_lim}. While all network buses must satisfy the voltage limits in~\cref{eq:v_lim}, generator bus voltage setpoints $V_g^{\mathrm{set}}$ are further restricted to a narrower range around their scheduled values via~\cref{eq:v_setpoint}. Finally, \cref{eq:slack_angle} sets the reference voltage angle at slack buses. Note that in~\cref{eq:v_setpoint,eq:slack_angle}, we index voltage and angle quantities by generator rather than by bus for conciseness; each quantity refers to the bus at which the generator is connected.

The \gls{pst} angles $\phi_{ij}$ are constrained to be within a discrete set of values, i.e.,
\begin{align}
       & \phi_{ij} \in \Phi_{ij}, \quad \forall(i,j) \in \mathcal{L}, \label{eq:pst_lim}
\end{align}
where $\Phi_{ij}$ is the set of allowable phase shift angles for the transformer on line $(i,j)$, and $\Phi_{ij} = \{0\}$ if line $(i,j)$ does not contain a \gls{pst}.
Lastly, thermal line limits for line $(i,j)$ are enforced via soft constraints
\begin{align}
     & P_{ij}^2 + Q_{ij}^2 \le (S_{ij}^{\max} + \alpha_{ij})^2, \quad \forall (i,j) \in \mathcal{L}. \label{eq:overload}
\end{align}
Here, the slack variable $\alpha_{ij} \ge 0$ permits temporary thermal overloads, which are penalized in the objective~\cref{eq:objective}.

%% file: sections/03_gnn_model.tex
\Glspl{gnn} are well suited to modeling power grids~\cite{liao2021reviewgraphneuralnetworks,piloto2024canosfastscalableneural}, which have a natural graph representation where buses map to nodes, and lines and transformers map to edges. We adopt the heterogeneous encode-process-decode architecture of \gls{canos}~\cite{piloto2024canosfastscalableneural}, but depart from that work in several important ways. First, whereas \gls{canos} is optimized through supervised regression, here we train entirely unsupervised using physics-based constraint penalties. This choice is motivated by the \gls{minlp} nature of the problem, which makes generating optimal solutions expensive. Unsupervised learning also sidesteps issues that arise when datasets contain multiple valid solutions for the same input~\cite{10446827, 10463193}. Second, we include a differentiable Newton--Raphson solver in the forward pass, which completes the \gls{gnn} predictions into a full AC power flow solution that satisfies power balance~\cite{DC3}.

Hyperparameters are tuned using Vizier~\cite{google_vizier} on a held-out validation set. The full model and training parameters are described in \cref{app:training_details}.

\subsection{Architecture}
\Cref{fig:37_scenario_and_model} illustrates the end-to-end model architecture. The encoder maps raw node and edge features to a shared latent space. The processor performs multiple rounds of message passing over the heterogeneous graph, allowing information to propagate across the network's topology. The decoder maps the final latent representations to \gls{pst} tap angles, generator voltage setpoints, and initial estimates of voltage magnitudes and angles that warm-start the power flow layer (\cref{sec:pf_layer}). The decoder also predicts slack generator power injections. Although these values are replaced with the power flow solution during the forward pass, they are used in an auxiliary regression loss to provide additional signal (\cref{sec:pf_regression}). \Gls{pst} tap angles are predicted as continuous values during training and rounded to the nearest discrete tap position during evaluation.

\subsection{Differentiable Power Flow}
\label{sec:pf_layer}
Following the predict-and-reconstruct paradigm~\cite{DeepOPF, DC3}, the implicit layer takes the predicted \gls{pst} tap angles, generator voltage setpoints, and warm-start voltage estimates to complete a full AC power flow solution. The layer runs an iterative Newton--Raphson routine until convergence, satisfying~\cref{eq:pf_p,eq:pf_q} by construction (up to configurable tolerance) rather than through soft penalties alone. This layer also enforces reactive power bounds at generator buses~\cref{eq:q_gen_lim} through PV-to-PQ bus type switching. If the optimization routine does not converge within the allotted steps, the power flow layer instead returns the raw model outputs, disabling the regression loss and relying on the imbalance constraint penalty to provide gradients.

To enable performant training and inference, we implement a custom solver in JAX, designed specifically for use within this layer. In particular, the solver pre-computes the symbolic factorization once on CPU, as part of model initialization. This allows the entire power flow step, including the linear solves, to run directly on GPU, significantly speeding up the overall inference time by avoiding redundant work and eliminating host-device synchronization overhead.

At convergence, the power flow equations define an implicit function $\mathbf{z}^*\left(\mathbf{a}\right)$, mapping the model's controllable outputs $\mathbf{a}$ (\gls{pst} tap angles and generator voltage setpoints) to the converged power flow state $\mathbf{z}^*$.\footnote{Concretely, $\mathbf{a} = (\boldsymbol{\phi}_\text{PST}, \mathbf{V}_g^\text{set}, \mathbf{P}, \mathbf{Q}_d, \boldsymbol{\theta}_s, \mathbf{Y})$, of which only $\boldsymbol{\phi}_\text{PST}$ and $\mathbf{V}_g^\text{set}$ are controlled by the model ($\mathbf{Y}$ denotes the network admittance matrix). The unknowns are $\mathbf{z} = (\boldsymbol{\theta}_{i \setminus s}, \mathbf{V}_{i \setminus g})$, with slack active power and generator reactive powers derived from $\mathbf{z}^*$ after convergence.}
By the implicit function theorem, the Jacobian of this mapping is
\begin{equation}
    \frac{\partial \mathbf{z}^*}{\partial \mathbf{a}} = -\left(\frac{\partial \mathbf{f}}{\partial \mathbf{z}}\right)^{-1} \frac{\partial \mathbf{f}}{\partial \mathbf{a}},
\end{equation}
where $\mathbf{f}(\mathbf{a}, \mathbf{z}) = \mathbf{0}$ is the system of power flow mismatch equations. In practice, we implement a custom vector-Jacobian product (VJP) rule that solves the adjoint linear system $\mathbf{u}^\top \frac{\partial \mathbf{f}}{\partial \mathbf{z}} = -\mathbf{w}^\top$ (where $\mathbf{w}$ is the output cotangent vector) using the power flow Jacobian that is already available from the final Newton--Raphson iteration. This avoids forming the full Jacobian and allows gradients to flow efficiently from the loss through the power flow solution back to the \gls{gnn} outputs, including the \gls{pst} tap angles.

This layer serves a dual purpose. During training, it provides the model with gradients through the converged solution, accounting for the nonlinear coupling between tap angles, voltages, and power flows. During inference, it ensures that the model's outputs satisfy AC power balance, eliminating the need for a separate post-hoc power flow correction step (such as using \texttt{pandapower} in prior work~\cite{piloto2024canosfastscalableneural}).

\subsection{Loss Function}\label{sec:loss}
We train the model in an unsupervised setting using a constraint-penalty loss. Model parameters are optimized using Schedule-Free AdamW~\cite{defazio2024road, loshchilov2019decoupled}, which applies iterate averaging instead of decaying the learning rate. This reduces training instability arising from the interaction of a time-dependent learning rate with the adaptive Lagrangian dual weighting of the voltage bound constraint (see \cref{sec:voltage_bounds}). The training loss is
\begin{equation} \label{eq:total_loss}
    \mathcal{L}(G; \bm{\vartheta}) = \mathcal{L}_\text{obj}\left(G; \bm{\vartheta}\right) + \mathcal{L}_\text{pf}\left(G; \bm{\vartheta}\right) + \sum_{c \in \mathcal{C}} \lambda_c\left(t\right) \, \mathcal{L}_{\text{cons},c}\left(G; \bm{\vartheta}\right),
\end{equation}
where $G$ is the input graph, $\bm{\vartheta}$ denotes the model parameters, $\mathcal{L}_\text{obj}$ is the mean per-line thermal overload from~\cref{eq:objective}, $\mathcal{L}_\text{pf}$ is a power flow regression loss (\cref{sec:pf_regression}), and $\mathcal{L}_{\text{cons},c}$ is the aggregated constraint violation loss for constraint $c \in \mathcal{C}$ (power imbalances and voltage bounds), dynamically weighted by $\lambda_c(t)$ at training step $t$. For inequality constraints of the form $h\left(\mathbf{x}\right) \leq 0$ and equality constraints $g\left(\mathbf{x}\right) = 0$, the violation degree is $v_g = \left|g\left(\mathbf{x}\right)\right|$ and $v_h = \max\left(0, h\left(\mathbf{x}\right)\right)$, respectively.

\subsubsection{Voltage bound violations} \label{sec:voltage_bounds}
While the power flow layer enforces power balance by construction, voltage magnitude bounds~\cref{eq:v_lim} must be satisfied through soft penalties. We found these constraints to compete strongly with the congestion objective, creating a Pareto front between thermal loading reduction and voltage feasibility. Worst-case violations at individual buses proved particularly difficult to reduce despite low grid-wide averages. To address this, we apply three techniques to enforce voltage bounds: a steep per-element penalty at the constraint boundary, a generalized mean aggregation that emphasizes larger violations, and adaptive Lagrangian dual weighting.

\paragraph{Shifted power penalty}
We apply a shifted power penalty
\begin{equation}
    \psi\!\left(v_h\right) = \left(1 + v_h\right)^p - 1
\end{equation}
to each bus, where $v_h = \max\left(0,\, V_i - V_i^{\max}\right)$ (and analogously for the lower bound). This penalty is zero inside the feasible region and grows as the $p$-th power of the violation outside it. Its gradient at the constraint boundary equals $p$, providing a strong corrective signal even for small violations.

\paragraph{Power mean aggregation}
The per-element penalties $\psi_i$ across all $N$ buses are aggregated into the voltage constraint loss using a power mean,
\begin{equation}
    \mathcal{L}_{\text{cons},V} = \left(\frac{1}{N}\sum_{i=1}^{N} \psi_i^{\,q}\right)^{\!1/q},
\end{equation}
which interpolates between the arithmetic mean ($q = 1$) and the maximum ($q \to \infty$). For $q > 1$, this amplifies above-average violations while avoiding the sparse, single-bus gradients of a hard maximum.

\paragraph{Adaptive weighting}
The voltage bound weight $\lambda_V$ is adapted during training using the Lagrangian dual framework~\cite{fioretto2020lagrangiandualityconstraineddeep}, updated via gradient ascent
\begin{equation} \label{eq:dual_update}
    \lambda_V \leftarrow \lambda_V + \eta_{\mathrm{dual}} \cdot \bar{v}_c\!\left(\bm{\vartheta}\right),
\end{equation}
where $\eta_{\mathrm{dual}}$ is the dual learning rate. The violation signal $\bar{v}_c = \mathrm{clip}\!\left(\bar{v}_V / \epsilon_V - 1,\; 0,\; 1\right)$ incorporates a tolerance $\epsilon_V\approx 10^{-3}\pu$ such that $\lambda_V$ only increases when the mean voltage violation $\bar{v}_V > \epsilon_V$, preventing the multiplier from growing for negligible violations. The multiplier is initialized to $\lambda_{\mathrm{init}}$ and held fixed during an initial warm-up period, allowing the model to learn reasonable solutions before dual updates begin.

\subsubsection{Power flow regression loss} \label{sec:pf_regression}
To accelerate the convergence of the power flow layer, we include an auxiliary regression loss that penalizes the difference between the \gls{gnn} decoder predictions and the converged power flow solution. The weight of this term decays linearly from~$1$ to~$0$ over an initial training phase. Early on, this encourages the model to learn near-feasible solutions that yield fast convergence. Once predictions are accurate enough for the solver to converge reliably, the term becomes redundant and the model is trained solely on the objective and constraint losses.

%% file: sections/04_dataset_generation.tex
Existing power systems benchmarks focus on standard \gls{opf} with controllable generation~\cite{lovett2024opfdatalargescaledatasetsac, opflearn}, and do not provide post-market congested scenarios. We therefore construct datasets from the \gls{goc3} test grids~\cite{goc3}, which were designed to mimic realistic transmission networks. Starting from these reference grids, we generate a large and diverse set of congested operating scenarios via a multi-axis stochastic perturbation pipeline, followed by an AC \gls{opf} solve step that fixes the generator dispatch and load served. This mirrors operational settings in markets such as those in Europe~\cite{EUprices}, where generator dispatch is fixed at market clearing and congestion must subsequently be managed through other control actions. This section provides a high-level overview of the dataset construction. Full implementation details and parameter values are given in \cref{app:dataset}.

\subsection{Network Topologies}
We consider three \gls{goc3} networks of increasing size: the 37-, 617-, and 1576-bus systems (see \cref{tab:basics}). With 33 discrete tap positions per \gls{pst}, the configuration space grows exponentially: from $33^2 \approx 10^3$ for the 37-bus system to $33^6 \approx 10^9$ for the 617-bus system and $33^{29} \approx 10^{44}$ for the 1576-bus system. The 37-bus system, with only two \glspl{pst}, serves as a validation case and a reference point for studying how model performance scales to larger networks. The 617-bus system is substantially larger, and with six \glspl{pst}, brute-force search is already intractable across its combinatorial space. The 1576-bus system is the largest test case, with 29~\glspl{pst} and 615 generators, resulting in more than 3{,}000 decision variables.

\begin{table}[t!]
\centering
\caption{Network and problem properties of the dataset.}
\label{tab:basics}
\begin{tabular}{l ccc}
\toprule
 & \textbf{37-bus} & \textbf{617-bus} & \textbf{1576-bus} \\
\midrule
AC lines                                   & 43    & 723     & 2{,}230 \\
Transformers                               & 14    & 130     & 144     \\
\quad of which PSTs                        & 2     & 6       & 29      \\
Generators $|\mathcal{G}|$                 & 8     & 94      & 615     \\
\quad of which slack $|\mathcal{G}_s|$     & 1     & 3       & 10      \\
Loads $|\mathcal{D}|$                      & 26    & 405     & 1{,}450 \\
Decision variables                         & 84    & 1{,}334 & 3{,}796 \\
PST configurations                         & $\approx 10^3$ & $\approx 10^9$ & $\approx 10^{44}$ \\
\bottomrule
\end{tabular}
\end{table}

\subsection{Scenario Generation}
The pipeline addresses two well-known challenges in generating synthetic power systems data. First, the standard approach of perturbing each load independently~\cite{opflearn, lovett2024opfdatalargescaledatasetsac, fioretto2020lagrangiandualityconstraineddeep} leads to low variability in total system load due to concentration of measure~\cite{bau2025principled,klamkin2025pglearn}. We depart from this by instead sampling a global scaling factor for the total demand and then distribute it across individual buses using a symmetric Dirichlet distribution~\cite{deihim2024initialestimate, bau2025principled}. This produces heteroscedastic per-bus loads while maintaining direct control over total system loading. Second, because nominal \gls{goc3} thermal ratings are high enough that even large demand increases rarely induce congestion, we apply a fixed, data-driven scaling factor across all examples. For a given network, let $S_k$ denote the apparent power flow on branch~$k$ under the unperturbed reference dispatch and $S_k^{\max}$ its thermal rating. We define the critical utilization as $u_c = \max_k |S_k| / S_k^{\max}$, i.e., the loading fraction of the most heavily utilized branch. We then set all line ratings to $u_c \cdot m$ times their original values, where $m < 1$ is a margin parameter that controls the congestion severity. This scaling brings many branches closer to or beyond their thermal limits, adding stress across the entire network. The maximum overload is bounded through the inner AC \gls{opf} solve step (see \cref{app:dataset_opf}). Line ratings remain fixed across all examples.

The pipeline also perturbs generator costs, renewable generation bounds, generator commitment status, load cost curves, and \gls{pst} initial conditions. \Gls{pst} locations are selected via a sensitivity-based search to ensure they are placed where they can meaningfully influence congested branches (see \cref{app:dataset_pst}), measured as the ability of a traditional optimizer to reduce congestion with a given \gls{pst} placement.

\Cref{fig:37_scenario_and_model}a shows a representative example of the 37-bus grid after applying the perturbation pipeline. Congestion can appear on lines in different parts of the network, often far from any \gls{pst} branch. Redirecting flow away from one congested line may cause another to become overloaded, push a voltage against its limits, or drive a generator's reactive power to a bound. This nonlinear coupling between \gls{pst} settings, voltages, and power flows makes optimal \gls{pst} control challenging, particularly as the network size grows.

For each network, we generate 27{,}000 training, 1{,}500 validation, and 1{,}500 test examples in double precision.

%% file: sections/05_baselines.tex
In addition to reporting the unoptimized \emph{Initial Congestion} state (where \gls{pst} settings remain unchanged after market clearing), we compare our model against two baselines: 
\emph{Relax-then-Round}, where \gls{pst} angles are relaxed to be continuous, optimized using a conventional solver, and rounded to the nearest feasible discrete value; and \emph{Fixed-PSTs}, where voltage magnitudes, reactive power, and slack generator output are optimized but \gls{pst} tap angles are held fixed, isolating the contribution of \gls{pst} control.

\subsection{Relax-then-Round Baseline}
This baseline solves an optimization very near to the full formulation of the congestion management problem. Because solving the exact non-convex \gls{minlp} is computationally intractable at scale, we relax the integrality constraint in \cref{eq:pst_lim} to restrict \gls{pst} angles to a continuous range
\begin{align}
    & \phi_{ij}^{\min} \le \phi_{ij} \le \phi_{ij}^{\max}, \quad \forall\left(i,j\right) \in \mathcal{L}. \label{eq:pst_lim2} 
\end{align}
After solving the relaxed problem, the continuous tap angles $\tilde{\phi}_{ij}$ are rounded to the nearest feasible discrete value $\phi^*_{ij} = \arg\min_{f \in \Phi_{ij}} |\tilde{\phi}_{ij} - f|$, and the AC optimization is re-solved with the tap angles fixed to $\phi^*_{ij}$.

\subsection{Fixed-PSTs Baseline}
This baseline actively minimizes congestion by solving the same optimization as Relax-then-Round but with all \gls{pst} tap angles held fixed at their initial values. Voltage magnitudes and angles (except for the slack buses), reactive power injections, and slack generator output are optimized. This isolates the contribution of \gls{pst} tap angle optimization: any improvement over this baseline can be attributed to the \gls{pst} settings themselves.

%% file: sections/06_evaluation_metrics.tex
To assess performance, we define metrics that measure thermal overloads across all transmission lines (transformer ratings in the \gls{goc3} networks are sufficiently high that they never overload) as well as AC constraint feasibility.

\noindent \textbf{Total Overload [pu]}: The objective value in \cref{eq:objective} averaged across all samples $k \in \mathcal{K}$ in the evaluation set
\begin{align}
    OL_{\mathrm{ttl}} = \frac{1}{|\mathcal{K}|} \sum_{k \in \mathcal{K}} \sum_{(i,j) \in \mathcal{L}}\alpha_{ij, k},
\end{align}
where the subscript $k$ indexes the evaluation sample.

\noindent \textbf{Congestion Profile}: The objective targets total overload and does not prescribe how residual congestion is distributed across the network. To provide additional insight, we report two additional congestion metrics averaged over all samples $k \in \mathcal{K}$. We define \emph{line loading} relative to its thermal rating as $LL_{ij,k} = (1 + \alpha_{ij,k} / S^{\max}_{ij}) \cdot 100\%$, which exceeds $100\%$ whenever a branch is overloaded ($\alpha_{ij,k} > 0$). We then report the \emph{number of overloaded lines} $N_{\mathrm{OL}}$ and the \emph{maximum loading} $\max_{(i,j) \in \mathcal{L}} LL_{ij,k}$ across all branches.

\noindent \textbf{Constraint Feasibility [pu]}: We also assess feasibility with respect to AC operating limits. Active and reactive power imbalances are zero up to solver tolerance by construction, since the baselines solve an AC power flow or AC \gls{opf}, and the model incorporates a differentiable power flow solver (see \cref{sec:pf_layer}). Generator reactive power limits are enforced through PV-to-PQ bus type switching in the power flow layer. For voltage magnitudes, we define the per-bus violation as $v^{\mathrm{vio}}_{i,k} = \max(0,\, V_{i,k} - V_i^{\max}) + \max(0,\, V_i^{\min} - V_{i,k})$ and report the mean ($v^{\mathrm{vio}}_{\mathrm{mean}}$) and maximum ($v^{\mathrm{vio}}_{\max}$) violations across all buses, averaged over all evaluation samples.

%% file: sections/07_results.tex
We evaluate CANOS-PST against the two baselines defined in \zcref{sec:baselines}, using IPOPT~\cite{IPOPT} within JuMP~\cite{Lubin2023} for all numerical solves, and with CANOS-PST results averaged over 10 seeds. While CANOS-PST converged on 100\% of test examples across all grids, all metrics are reported on the intersection where the numerical baselines also converged (see \zcref{app:baseline_convergence}).

\subsection{Congestion Management}
\zcref{fig:overall_results} compares the \gls{ecdf} of $OL_{\mathrm{ttl}}$ for all methods across the three test networks, and summary statistics are given in \zcref{tab:main_results}. The \gls{ecdf} plots show the fraction of evaluation scenarios where the total overload $OL_{\mathrm{ttl}}$ is at or below a given threshold. Across all three grids, the gap between the Fixed-PSTs baseline (which fixes the \gls{pst} angles and optimizes the rest of the problem) and the PST-optimizing methods confirms that \gls{pst} control is the primary driver of congestion relief, rather than the voltage and slack adjustments alone.

On the 37-bus system, CANOS-PST matches Relax-then-Round in total overload and achieves the lowest $LL_{\max}$, while slightly increasing the number of overloaded lines. On the 617-bus system, CANOS-PST reduces $OL_{\mathrm{ttl}}$ by 22\% relative to the initial state, close to the 27\% achieved by Relax-then-Round, with comparable reductions in $LL_{\max}$ and $N_{\mathrm{OL}}$. On the 1576-bus system, CANOS-PST reduces $OL_{\mathrm{ttl}}$ by 31\%, $LL_{\max}$ by 5.1\%, and $N_{\mathrm{OL}}$ by 21\% relative to the initial state.

\subsection{Inference Time}\label{sec:inference_time}

\begin{figure}[t!]
    \centering
    \includegraphics[width=.9\linewidth]{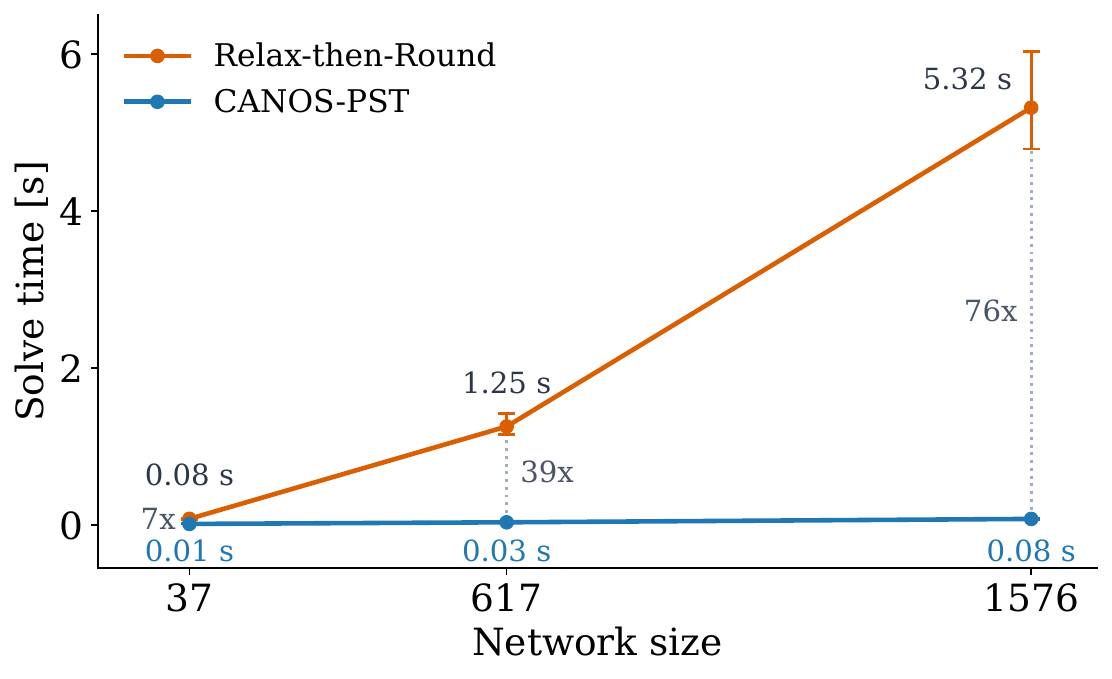}
    \caption{Per-instance solve time for Relax-then-Round and CANOS-PST as a function of network size (markers show median; error bars show interquartile range, 25th--75th percentiles). While a 43$\times$ increase in network size leads to a 66$\times$ increase in solve time for Relax-then-Round, CANOS-PST scales by a factor of only 6, achieving a 76$\times$ speedup at 1576 buses.}
    \label{fig:timing_comparison}
\end{figure}

\zcref{fig:timing_comparison} compares per-instance solve times. Baseline solve times grow rapidly with network size, whereas CANOS-PST remains in the millisecond range for all grids. On the 1576-bus system, CANOS-PST is 76$\times$ faster than Relax-then-Round.

\begin{figure}[t!]
    \centering
    \includegraphics[width=.9\linewidth]{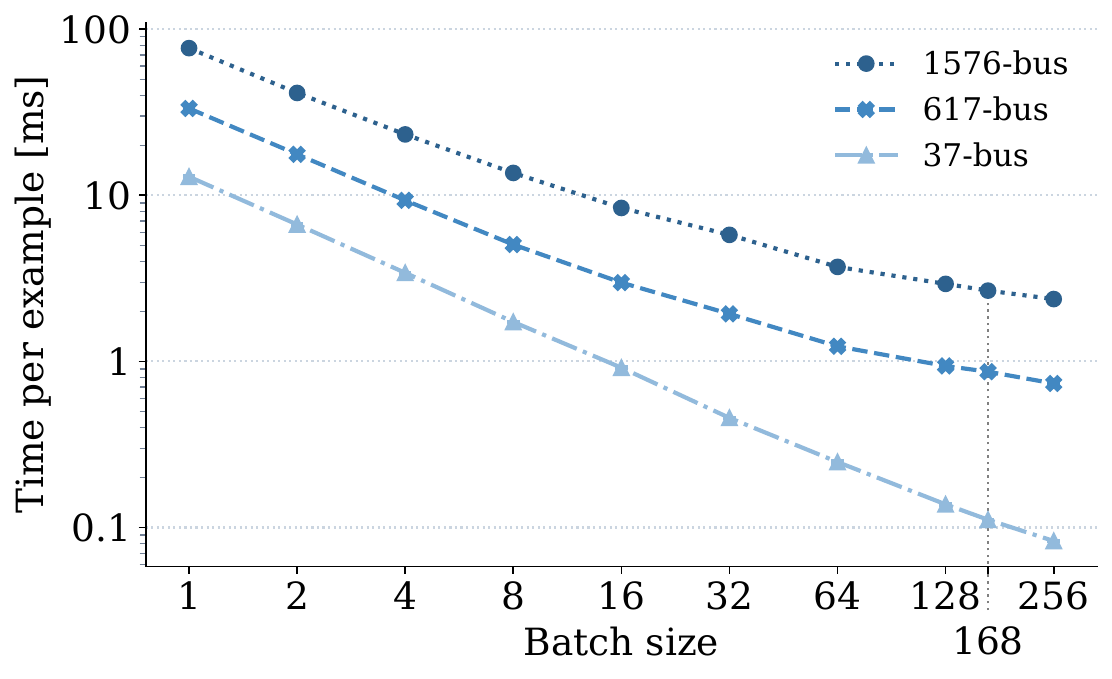}
    \caption{CANOS-PST per-instance inference time as a function of batch size (log-log scale). Batching amortizes fixed hardware costs, reducing per-instance time as more scenarios are processed in parallel. Batch size 168 corresponds to the hourly resolution of a one-week planning horizon.}
    \label{fig:parallel_inference}
\end{figure}

\zcref{fig:parallel_inference} shows that per-instance time decreases with batch size, as batching amortizes fixed hardware costs. This is particularly relevant for operational planning: a week-ahead horizon at hourly resolution requires 168 scenarios. At batch size 168, CANOS-PST processes the full 1576-bus planning horizon in less than half a second, compared to roughly 16 minutes for Relax-then-Round. This advantage compounds in settings that require many scenario realizations, such as probabilistic security assessment or multi-period optimization with temporal coupling. For example, for 500 realizations of load forecasts in a week-ahead optimization, a conventional solver would take nearly a week to provide solutions, whereas CANOS-PST would take under 4 minutes.

\subsection{Constraint Feasibility}

Power balance and generator reactive power limits are enforced by construction for all methods (\zcref{sec:eval_metrics}). Fixed-PSTs and Relax-then-Round also enforce voltage bounds through IPOPT. CANOS-PST has negligible violations, peaking on the 37-bus system at $v^{\mathrm{vio}}_{\max} = 5.65 \times 10^{-3}\pu$ and $v^{\mathrm{vio}}_{\mathrm{mean}} = 1.95 \times 10^{-4}\pu$, and dropping even lower on the larger grids.

\begin{table*}[t!]
\centering
\caption{Congestion management and constraint feasibility results (mean $\pm1$ SEM). Both the compute-intensive Relax-then-Round numerical baseline and CANOS-PST reduce congestion in all grids. CANOS-PST performs competitively with Relax-then-Round, with negligible voltage violations.}
\label{tab:main_results}
\newcommand{\tpm}[1]{{\scriptsize$_{\pm\text{#1}}$}}
\setlength{\tabcolsep}{4pt}
\begin{tabular}{l l c c c c c}
\toprule
\textbf{Grid} & \textbf{Method}
  & $OL_{\mathrm{ttl}}$ [pu]
  & $LL_{\max}$ [\%]
  & $N_{\mathrm{OL}}$
  & $v^{\mathrm{vio}}_{\max}$ [$\times 10^{-3}$\,pu]
  & $v^{\mathrm{vio}}_{\mathrm{mean}}$ [$\times 10^{-5}$\,pu] \\
\midrule
\multirow{4}{*}{37}
  & Initial congestion
    & 1.01\tpm{0.01}          & 135.0\tpm{0.3}          & 3.58\tpm{0.04}          & 0                & 0              \\
  & Fixed-PSTs
    & 0.96\tpm{0.01}          & 136.6\tpm{0.4}          & 3.54\tpm{0.04}          & 0                & 0              \\
  & Relax-then-Round
    & \textbf{0.67}\tpm{0.01} & 129.2\tpm{0.4}          & \textbf{3.04}\tpm{0.04} & 0                & 0              \\
  & CANOS-PST
    & 0.68\tpm{0.01}          & \textbf{128.4}\tpm{0.4} & 3.64\tpm{0.04}          & 5.65\tpm{0.23}  & 19.5\tpm{0.9}  \\
\midrule
\multirow{4}{*}{617}
  & Initial congestion
    & 4.18\tpm{0.04}          & 142.3\tpm{0.2}          & 9.64\tpm{0.08}          & 0                & 0              \\
  & Fixed-PSTs
    & 3.65\tpm{0.04}          & 138.6\tpm{0.3}          & 9.38\tpm{0.08}          & 0                & 0              \\
  & Relax-then-Round
    & \textbf{3.04}\tpm{0.03} & \textbf{134.3}\tpm{0.3} & \textbf{8.19}\tpm{0.08} & 0                & 0              \\
  & CANOS-PST
    & 3.27\tpm{0.03}          & 135.1\tpm{0.3}          & 8.60\tpm{0.08}          & 0.70\tpm{0.04}  & 0.3\tpm{0.0}   \\
\midrule
\multirow{4}{*}{1576}
  & Initial congestion
    & 15.35\tpm{0.14}         & 146.0\tpm{0.1}          & 24.19\tpm{0.12}         & 0                & 0              \\
  & Fixed-PSTs
    & 14.66\tpm{0.14}         & 148.2\tpm{0.1}          & 23.58\tpm{0.12}         & 0                & 0              \\
  & Relax-then-Round
    & \textbf{9.38}\tpm{0.13} & \textbf{138.5}\tpm{0.3} & \textbf{18.13}\tpm{0.15}& 0                & 0              \\
  & CANOS-PST
    & 10.55\tpm{0.13}         & 140.9\tpm{0.3}          & 19.05\tpm{0.13}         & 1.89\tpm{0.09}  & 0.2\tpm{0.0}   \\
\bottomrule
\end{tabular}
\end{table*}

%% file: sections/08_conclusion.tex
In this paper, we addressed power grid congestion management with phase-shifting transformers (PST) using graph neural networks. Our model, CANOS-PST, achieves congestion relief nearly identical to a competitive numerical baseline while operating at speed and scale. On the largest 1576-bus network, it reduces thermal overloads by 31\%, which is within 7.6 percentage points of Relax-then-Round, while solving single instances 76$\times$ faster. Furthermore, unlike numerical solvers, CANOS-PST can batch scenarios in parallel on a single GPU, achieving a 2{,}456$\times$ speedup over IPOPT at batch size 256. Combining AC accuracy with millisecond inference, CANOS-PST is applicable across all time horizons: from real-time operations, to large week-ahead planning exercises, to longer-term bulk studies evaluating hundreds of thousands of scenarios.

While these results demonstrate the effectiveness of CANOS-PST, there are also limitations. First, whereas this work only considers static base-case snapshots, some real-world congestion management applications involve contingency analysis or multi-period optimization. Second, as our results show, \glspl{pst} alone cannot always relieve all congestion. In practice, residual overloads must be addressed by combining \gls{pst} optimization with complementary actions such as bus coupler switching, topology reconfiguration, and redispatch. We leave these extensions, as well as using CANOS-PST for optimal \gls{pst} placement, for future work.

%% file: sections/11_acknowledgement.tex
The authors would like to thank Tamás Visy, Xiying Liu, Ronja Sauerteig Tollmann, Malte Rohden, Conor O'Malley, Ruben Skorupinski, Jacob Tran, Tim Breitenbach, Marc Hohmann, Felix Tangerding, Valentine Rehn, Stavros Karagiannopoulos, and Matthias Bucher for their advisement on this project and their input regarding the real-world applicability of our models.

%% file: sections/A_training_details.tex
All experiments are run on a single NVIDIA H100 GPU. Hyperparameters are tuned per grid size using Vizier~\cite{google_vizier} on a held-out validation set, and are summarized in \cref{tab:hyperparameters}. We train for 200{,}000 steps, and the best checkpoint is selected based on validation performance.

The \gls{gnn} uses a hidden size of 128 with post-layer normalization. The processor uses single-hidden-layer MLPs for each message function. We use Schedule-Free AdamW~\cite{defazio2024road, loshchilov2019decoupled}, with a learning rate that warms up linearly from $0$ to a peak value and then remains constant. Gradient norms are clipped at 2.0. Power imbalance constraints use an L1 penalty with mean aggregation and a constant weight of $\lambda_{\text{imb}}=1.0$. Voltage bound constraints use a shifted power penalty with power mean aggregation, weighted by the Lagrangian dual framework (see \cref{sec:loss}).

\begin{table}[t]
\centering
\caption{Hyperparameters for each grid size.}
\label{tab:hyperparameters}
\footnotesize
\setlength{\tabcolsep}{3.5pt}
\begin{tabular}{ll c c c}
\toprule
\textbf{Category} & \textbf{Hyperparameter} & \textbf{37} & \textbf{617} & \textbf{1576} \\
\midrule
\multirow{4}{*}{Architecture} 
& MP steps                    & 9        & 11       & 12       \\
& Enc.\ MLP layers            & 2        & 2        & 3        \\
& Dec.\ hidden size           & 256      & 64       & 256      \\
& Dec.\ MLP layers            & 1        & 2        & 3        \\
\midrule
\multirow{5}{*}{Optimizer} 
& Peak lr ($10^{-4}$)         & 1.88     & 2.31     & 4.37     \\
& Warmup steps                & 2{,}000  & 11{,}575 & 16{,}539 \\
& Weight decay                & 0.081    & 0.017    & 0.0067   \\
& SF $\beta_1$                & 0.93     & 0.91     & 0.92     \\
& Batch size                  & 20       & 12       & 5        \\
\midrule
\multirow{2}{*}{Training} 
& PF regr.\ decay steps       & 10{,}219 & 6{,}000  & 19{,}324 \\
& $\lambda_{\text{obj}}$      & 7.81     & 14.7     & 18.8     \\
\midrule
\multirow{6}{*}{\shortstack[l]{Voltage\\constraints}} 
& Shifted power $p$           & 31.7     & 14.7     & 24.9     \\
& Power mean $q$              & 11.3     & 8.60     & 13.4     \\
& $\lambda_{\mathrm{init}}$   & 0.02     & 0.30     & 1.70     \\
& $\eta_{\mathrm{dual}}$                     & 0.026    & 0.080    & 0.029    \\
& Dual start step             & 25{,}675 & 17{,}878 & 36{,}272 \\
& Dual update interval        & 660      & 718      & 399      \\
\bottomrule
\end{tabular}
\end{table}

%% file: sections/B_baseline_convergence.tex
While CANOS-PST converged on 100\% of test examples across all grids, the IPOPT-based numerical baselines (Fixed-PSTs and two-stage Relax-then-Round) converged on ${\ge}\,99.9\%$ of examples on the 37- and 617-bus systems, and on 79.4\% and 59.7\% of examples, respectively, on the 1576-bus system. On the 1576-bus system, an alternative baseline variant that solves only the first-stage relaxed optimization problem, rounds the tap angles, and runs AC power flow (matching the post-rounding evaluation protocol of CANOS-PST) converged on 100\% of the examples. While its congestion reduction remained comparable (2.80\% lower $OL_{\mathrm{ttl}}$ relative to Relax-then-Round), skipping the second optimization introduced small post-rounding voltage magnitude violations (${\approx}\,10^{-4}\pu$). Similarly, CANOS-PST achieves a 29\% $OL_{\mathrm{ttl}}$ reduction on the full 1576-bus dataset (vs.\ 31\% on the intersected subset). This confirms that the lower convergence rate of two-stage Relax-then-Round stems from re-enforcing hard voltage bounds after discrete rounding rather than power flow insolvability, and shows that our core conclusions regarding congestion relief and inference speedup hold under either baseline variant.

%% file: sections/C_dataset_details.tex
Our dataset generation pipeline transforms a reference \gls{goc3} grid into a congested operating scenario in two stages: (1) stochastically perturbing the grid state and scaling line ratings by a critical factor, and (2) solving an AC OPF to determine generator dispatch and load served.

\subsubsection{Perturbation Stage}
We apply four main perturbations.

\paragraph{Load Perturbation}\label{app:dataset_load}

Standard approaches to generating AC OPF datasets perturb each bus load independently by sampling a scaling factor from a uniform distribution around the nominal value \cite{opflearn, lovett2024opfdatalargescaledatasetsac, fioretto2020lagrangiandualityconstraineddeep}. As noted by \cite{bau2025principled}, this leads to concentration of measure: by the central limit theorem, the total system load across independently perturbed samples concentrates tightly around its mean, especially for large networks. This limits dataset variability and constrains the diversity of generator dispatch solutions.

We adopt a three-step procedure that addresses this by controlling both the total system load and the per-bus distribution:
\begin{itemize}
    \item \textbf{Perturbing load bounds and \textit{solving} for demand.} Instead of directly scaling loads ($P_d$, $Q_d$), we scale the bounds provided by the \gls{goc3} reference grids. For an arbitrary scaling factor $w$, the real power load bounds are scaled as $P_d^{\min} = w \cdot P_{d}^{\min, ref}$ and $P_d^{\max} = w \cdot P_d^{\max, ref}$. The actual loads served are determined in the AC OPF solve step alongside generator dispatch.
    \item \textbf{Global scaling.} We first sample a global scaling factor $\gamma \sim \mathcal{U}(1 - \delta_L, 1 + \delta_U)$ with $\delta_L = 0.0$ and $\delta_U = 0.5$, which controls the overall scaling of the load bounds. This ensures that the dataset spans a wide range of total demand conditions.
    \item \textbf{Heteroscedastic redistribution.} We draw per-bus weights $\mathbf{w} \sim \text{Dir}(\mathbf{1})$ from a symmetric Dirichlet distribution with concentration parameter $\alpha = 1$ \cite{deihim2024initialestimate}, then scale the power bounds of each bus~$i$ by $\gamma \cdot N \cdot w_i$, where $N$ is the number of loads. Since $\text{Dir}(\mathbf{1})$ is the uniform distribution over the simplex, the total load is distributed across buses uniformly at random over all possible allocations, producing high per-bus variability while exactly achieving the target total demand in expectation.
\end{itemize}

To further increase variability by mixing load patterns across periods, we first independently sample a donor time step \textit{per load bus} from the multi-period \gls{goc3} reference scenario and adopt its upper and lower bounds prior to scaling.

\paragraph{Generator and Cost Perturbations} \label{app:dataset_gen}

To increase solution diversity, we apply several additional perturbations:

\begin{itemize}
    \item \textbf{Generator commitment perturbation.} Each generator (excluding must-run, outage, and slack generators) has a 20\% probability of switching to a randomly selected commitment state (fully on, fully off, turning on, or turning off). 
    \item \textbf{Generator cost perturbation.} The cost curves of thermal generators are scaled by a factor drawn uniformly from $\mathcal{U}(0.85, 1.15)$ per generator and per sample. Renewable generators, identified as zero-cost generators with time-varying capacity bounds, are excluded from this perturbation. This changes the relative merit order of generators across samples, leading to more varied dispatch solutions.
    \item \textbf{Renewable generation bounds.} For renewable generators, bounds $P_g^{\min}$ and $P_g^{\max}$ are expanded by sampling new values between their current per-time step value and the extremal value observed across all time steps.
    \item \textbf{Load cost jitter.} The marginal cost of each piecewise-linear load cost curve block is independently perturbed by multiplicative noise drawn from $\mathcal{U}(1 - r, 1 + r)$ with $r = 0.3$. Slopes are clamped to maintain convexity (non-increasing marginal benefit ordering). When bound perturbations change $P_d^{\max}$, the curve is also rescaled so that block boundaries track the new capacity. This introduces additional variability when determining load served.
\end{itemize}

\paragraph{Line Rating Scaling and Congestion Generation} \label{app:dataset_congestion}
Because the \gls{goc3} reference thermal limits are too high for load perturbations alone to induce violations, we compute each grid's \emph{critical utilization} $u_c$, which is the maximum branch loading fraction under the unperturbed reference dispatch:
\begin{equation} \label{eq:critical_factor}
    u_c = \max_k \frac{|S_k|}{S_k^{\max}},
\end{equation}
where $S_k$ is the apparent power flow on branch~$k$ and $S_k^{\max}$ is its thermal rating. Equivalently, $1 / u_c$ is the uniform scaling factor that would bring the most loaded branch to exactly 100\% utilization. We then scale all line ratings by the factor $u_c \cdot m$, using a fixed margin parameter $m = 0.8$. This scaling brings many branches closer to or beyond their thermal limits. The maximum thermal overload in each sample is bounded by the inner AC OPF solve step (\cref{app:dataset_opf}). The pre-computed values of $u_c$ for each grid are given in \cref{tab:dataset_params}.

\paragraph{\Gls{pst} Configuration} \label{app:dataset_pst}
A fraction of the transformers are designated as \glspl{pst} (\cref{tab:dataset_params}). Their locations are chosen by generating 100 samples of random transformer assignments and measuring which sample achieves the greatest congestion reduction with a numerical solver. We then fix \gls{pst} locations across all examples.

In real-world grids, \glspl{pst} are typically in a default position during normal operation and are adjusted only when specific operational scenarios require active congestion management. To reflect this, for each example we initialize 80\% of \glspl{pst} with tap angles set to zero. The remaining 20\% receive random initial tap angles sampled uniformly from a discrete set of 33 positions (16 positive, 16 negative, and zero) within the bounds. All \gls{pst} tap angle bounds are set to $\pm 0.3$~rad.

\subsubsection{AC OPF Solve Step} \label{app:dataset_opf}

After introducing these perturbations and initializing \gls{pst} tap angles, we solve an AC OPF to determine the generator dispatch and load served to yield a challenging congestion problem. This step uses:
\begin{itemize}
    \item \textbf{Hard power balance}: Power balance is enforced as hard equality constraints.
    \item \textbf{Thermal limits}: Thermal limit violation (i.e. congestion) is penalized in the objective with a configurable cost coefficient. We enforce an upper limit on the maximum amount of congestion per branch. This limit is randomly sampled per branch, per sample between $[140\%, 150\%]$ of the original thermal rating. 
    \item \textbf{Voltage magnitudes}: For generator buses, we constrain voltage magnitudes to $\pm 5\%$ of their setpoints (a tighter range than other buses) in the original \gls{goc3} data. 
\end{itemize}

The resulting solution is then fixed as the operating point for the \gls{pst} optimization problem.

Finally, we reject samples if they fail to yield a minimum number of overloaded branches (roughly 1\% of the total number of branches in the grid) and resample perturbations until this criterion is met. For each grid, we produce 30{,}000 valid samples in total at double precision, which we split into 27{,}000 training, 1{,}500 validation, and 1{,}500 test examples. Across the generated datasets, the pipeline produces overloads on 22, 215, and 429 unique lines in the 37-, 617-, and 1576-bus networks, respectively. \Cref{tab:dataset_params} summarizes the grid-specific generation parameters.

\begin{table}[t]
\centering
\caption{Dataset generation parameters for each grid size.}
\label{tab:dataset_params}
\begin{tabular}{l ccc}
\toprule
\textbf{Parameter} & \textbf{37-bus} & \textbf{617-bus} & \textbf{1576-bus} \\
\midrule
Scenario                       & 114   & 130   & 111   \\
PST fraction                   & 0.15  & 0.05  & 0.20  \\
Critical utilization $u_c$     & 0.079 & 0.104 & 0.010 \\
Minimum overloaded lines       & 1     & 5     & 20    \\
\bottomrule
\end{tabular}
\end{table}